\documentclass[conference]{IEEEtran}
\IEEEoverridecommandlockouts
\usepackage{times}

\usepackage[numbers]{natbib}
\usepackage{multicol}
\usepackage[bookmarks=true]{hyperref}

\usepackage{xcolor}
\usepackage{booktabs}
\usepackage{graphicx}
\usepackage{capt-of}
\usepackage{amsmath,amssymb}
\newcommand{\method}{NoteVLA}
\newcommand{\bench}{RoboMemArena}

\hypersetup{
   pdftitle={NoteVLA: Vision Language Models That Take Notes for Non-Markovian Manipulation Tasks},
   pdfauthor={Yaxin Zhao, Dianye Huang, Chenwei Wang, Yan Li, Zhongliang Jiang}
}

\begin{document}

\title{
NoteVLA: Vision Language Models That Take Notes for Non-Markovian Manipulation Tasks
}

\author{\authorblockN{Yaxin Zhao$^{1,2}$, Dianye Huang$^{2,\dagger}$, Chenwei Wang$^{2}$, Yan Li$^{3}$, and Zhongliang Jiang$^{2,\dagger}$}%
\thanks{$^{\dagger}$Corresponding authors (email: dianye.huang@hku.hk, zljiang@hku.hk)}%
\thanks{$^{1}$Harbin Institute of Technology, Harbin, China.}%
\thanks{$^{2}$Medical Intelligence and Robotic Cognition (MIRoC) Lab, Department of Mechanical Engineering, The University of Hong Kong (HKU), Hong Kong SAR, China.}%
\thanks{$^{3}$The Hong Kong University of Science and Technology (Guangzhou), Guangzhou, China.}}

\makeatletter
\let\@oldmaketitle\@maketitle
\renewcommand{\@maketitle}{\@oldmaketitle
  \begin{center}
    \includegraphics[width=0.98\textwidth]{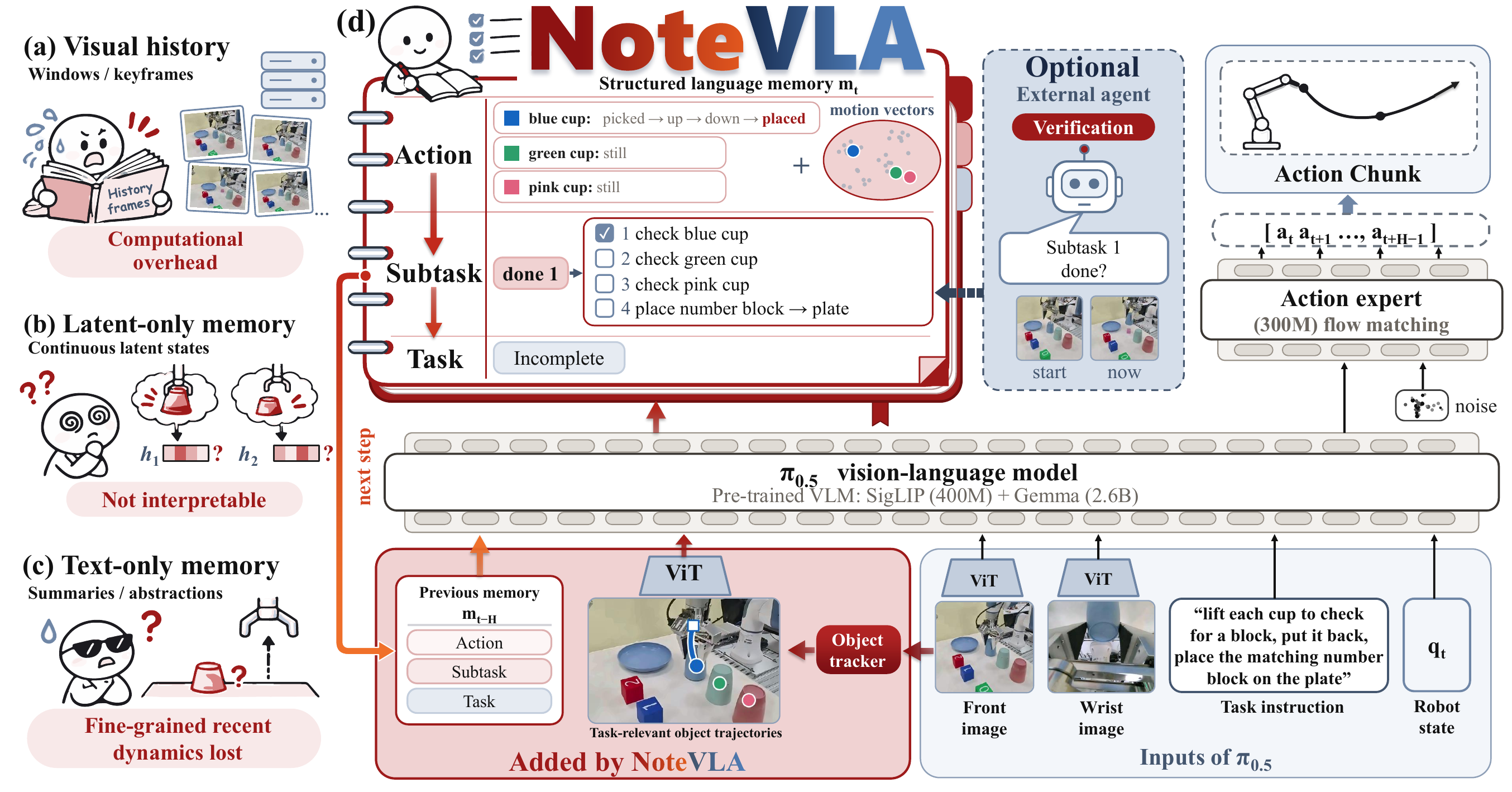}
    \captionof{figure}{Existing memory representations (a-c), and \method\ (d), which annotates the object trajectories of the last action chunk on the front image and updates a three-level structured language memory that is fed back at the next step and can be optionally audited by an external agent.}
    \label{fig:overview}
  \end{center}
  \vspace{-0.5em}}
\makeatother

\maketitle
\setcounter{figure}{1}
\begin{abstract}
Most vision-language-action (VLA) models rely solely on the current observation, failing to capture the non-Markovian nature of long-horizon tasks where identical instructions and current observations demand different actions. Existing representations struggle to unify fidelity, efficiency, and interpretability, because semantic abstractions discard granular recent dynamics, full histories incur prohibitive overhead, and continuous latents remain opaque. In this work,
we introduce \method, a framework that enables VLAs to actively ``take notes'' over long horizons by decoupling memory across timescales and modalities. For short-term memory, we track task-relevant objects online from RGB and annotate their trajectories over only the last action chunk directly on the current image. Grounded in this visual evidence, \method\ then progressively updates a three-level structured language memory from recording object motions (Action), checklist progress (Subtask) to termination status (Task). Moreover, because subtask transitions are formulated as explicit text edits, an off-the-shelf external VLM agent can verify completion claims against before-and-after images and rectify errors at test time without retraining the policy. Experimental results demonstrate substantial gains, compared with baseline, improving average success rates from 21.5\% to 58.5\% (64.6\% with external agent verification) across 26 tasks on \bench, from 65.2\% to 93.0\% across 10 tasks on LIBERO-Mem, and from 0\%--25\% to 65\%--90\% across three memory-dependent tasks on a physical Dobot arm.
Project website: \url{https://notevla-proj.github.io/}.
\end{abstract}

\IEEEpeerreviewmaketitle

\section{Introduction}
\label{sec:intro}
\par
Vision-language-action (VLA) models have demonstrated impressive performance in robot manipulation. Yet, most established VLAs, such as $\pi_{0.5}$~\cite{pi05}, OpenVLA/OFT~\cite{kim2024openvla}, and GR00T~\cite{bjorck2025gr00t}, predict actions solely from the current observation. This stateless paradigm implicitly assumes the task is Markovian, where the current observation encapsulates all information required to determine the next action. In practice, however, many long-horizon tasks are fundamentally non-Markovian, such as object swapping, action counting, and button pushing in RoboMME~\cite{dai2026robomme}, where optimal decisions depend on past interactions. Therefore, two trajectories sharing the same instruction and current observation can thus require different expert actions~\cite{liu2026ecomem}, which is called \textit{perceptual aliasing}~\cite{chrisman1992reinforcement} formulated as:
\begin{equation}
    \label{eq:problem_formulation}
    \pi^{\star}(\cdot \mid \ell, \mathbf{o}_{t-L:t}) \neq \pi^{\star}(\cdot \mid \ell, \mathbf{o}^{\prime}_{t-L:t}), \quad \text{s.t. } \mathbf{o}_t = \mathbf{o}^{\prime}_t,
\end{equation}
where $\mathbf{o}_{t-L:t}$ and $\mathbf{o}^{\prime}_{t-L:t}$ denote two observation histories spanning timesteps $t-L$ to $t$ that lead to different subsequent subgoals under the optimal policy $\pi^{\star}(\cdot)$.

\par
Resolving perceptual aliasing requires equipping policies with memory, yet existing representations struggle to balance fidelity, efficiency, and interpretability. Conditioning directly on full observation histories~\cite{contextvla, simplememvla, wang2026nativemem} incurs prohibitive computational overhead as horizons grow, while visual redundancy complicates temporal credit assignment and inflates data requirements. A line of works~\cite{memoryvla, liberomem} compress history into continuous latent states yielding compact representations for downstream tasks. However, this paradigm sacrifices interpretability, leaving failures opaque and precluding runtime diagnosis or correction. Conversely, summarizing history purely into high-level abstractions~\cite{haresh2026self, liu2026ecomem} preserves interpretability but discards the fine-grained recent dynamics needed for precise control and state-change verification. Therefore, from our perspective, the central challenge in non-Markovian tasks is to maintain a compact, interpretable memory that preserves both fine-grained recent dynamics and long-horizon task progress under limited data and compute budgets.

\par
To address this challenge, we introduce \method, a framework that enables VLAs to actively ``take notes'' over long horizons by decoupling memory across timescales and modalities: \emph{i).} capturing fine-grained recent dynamics via local geometric traces in image space, and \emph{ii).} maintaining long-horizon task progress via structured semantic notes in language space. For short-term memory, we track task-relevant objects online from RGB and annotate their trajectories over only the last action chunk directly on the current image. Unlike end-effector traces that merely reflect robot motion~\cite{gu2024rttrajectory}, short-window object trajectories provide direct, unambiguous physical evidence of state changes without visual clutter across repetitive steps. Grounded in this visual evidence, \method\ then progressively updates a three-level structured language memory from recording object motions (Action), checklist progress (Subtask) to termination status (Task), leveraging the native semantic priors of the VLM within the VLA rather than learning long-term visual representations from scratch. 

\par
In summary, this study investigates non-Markovian manipulation tasks under perceptual aliasing through interpretable visual-linguistic memory. We introduce \textit{(i)}~\method, a note-taking framework that compresses long-horizon execution history into a three-level structured language memory (\textit{Action}, \textit{Subtask}, and \textit{Task}) updated via discrete state transitions; \textit{(ii)}~an object-centric short-term memory that overlays online-tracked object trajectories from the last action chunk onto the current image, complemented by supervised, text-decodable motion vectors to capture fine-grained physical state changes without visual clutter; and \textit{(iii)}~a training-free verification mechanism in which an off-the-shelf VLM agent audits subtask completion against before-and-after observations and rectifies execution failures at test time. We instantiate \method\ with $\pi_{0.5}$~\cite{pi05} and evaluate it against memory-augmented baselines and ablations in both simulation and the real world. Experimental results demonstrate that \method\ improves the average success rate from 21.5\% to 58.5\% (64.6\% with external agent verification) across 26 tasks on \bench~\cite{robomemarena}, from 65.2\% to 93.0\% across 10 tasks on LIBERO-Mem~\cite{liberomem}, and from 0\%--25\% to 65\%--90\% across three memory-dependent tasks on a physical Dobot arm, validating the effectiveness of grounding structured language notes in recent object motion.

\section{Related Work}
\label{sec:related_work}

\subsection{Visuomotor Policies with Visual Memory}
Conventional visuomotor policies incorporate temporal context by stacking recent observations~\cite{brohan2022rt}, aggregating historical features~\cite{contextvla}, or maintaining recurrent hidden states~\cite{li2024vision}. To capture longer-horizon dependencies in VLAs, recent methods condition directly on native-video histories~\cite{simplememvla,wang2026nativemem}, retrieve salient keyframes~\cite{memer,yang2026eventvla}, or compress past interactions into continuous latent states~\cite{memoryvla,liberomem}. Yet dense visual streams incur growing computational cost while raw keyframes can omit structured task state such as repetition counts. Besides, the continuous latent states remain opaque, hindering failure diagnosis and precluding runtime intervention. Rather than scaling visual context or relying on black-box hidden states, \method\ records long-horizon progress into compact, human-readable language notes while keeping visual memory strictly local.

\subsection{Motion Trajectory Representations}
Representing scenes and motion via sparse geometric primitives offers a lightweight alternative to stacking raw video frames. Object-centric keypoint policies, such as Point Policy~\cite{haldar2025point}, P3-PO~\cite{levy2025p3}, and keypoint action tokens~\cite{di2024keypoint}, anchor perception and control on task-relevant object points to improve visuospatial generalization. To convey temporal dynamics directly in image space, RT-Trajectory~\cite{gu2024rttrajectory} conditions policies on 2D end-effector sketches. However, end-effector traces reflect robot motion rather than actual physical outcomes (e.g., a missed grasp resembles a successful one). Moving beyond robot paths, TraceVLA~\cite{zheng2025tracevla} applies visual trace prompting to strengthen spatial-temporal awareness, yet its semantic-agnostic point tracks lack persistent object identity. HistRISE~\cite{chen2026history} incorporates object-centric point tracking to encode interaction history, but accumulating trajectories over an entire episode induces visual clutter across repetitive steps and does not explicitly represent task progress. \method\ addresses these limitations by tracking task-relevant objects online and overlaying only their trajectories from the last action chunk onto the current image, pairing each clutter-free trace with a supervised, text-decodable motion vector to capture fine-grained physical state changes.

\subsection{Explicit Language Memory}
\par
Leveraging the semantic priors of pretrained VLMs, another line of work encodes interaction history directly in language. Moving beyond adaptive online reasoning in unified policies such as OneTwoVLA~\cite{onetwovla}, Notes-to-Self~\cite{haresh2026self} introduces persistent natural-language scratchpads to carry history across steps. To prevent free-form text from drifting or growing verbose over extended horizons, more structured designs ground task entities and completed events in a reusable concept memory (ECoMEM~\cite{liu2026ecomem}) or organize explicit language states hierarchically within a high-level policy (HeLM~\cite{kim2026helm}). However, purely linguistic abstractions discard the fine-grained recent dynamics required for precise control and physical outcome verification.

\par
To recover short-term visual grounding, MEM~\cite{torne2026mem} pairs long-horizon language summaries with short-horizon video clips. However, multi-frame video still retains substantial background redundancy, forcing the policy to learn action mappings directly from raw pixel. Besides, free-form summaries lack explicit state boundaries for reliable error auditing. Addressing execution verification more directly, agentic and harness-based frameworks such as BATON~\cite{xu2026don} and HarnessWAM~\cite{harnesswam} couple transition-aware memory with deliberation loops to check outcomes and revise plans, but embed these mechanisms within specialized agentic or world-model training pipelines. \method\ resolves both limitations in a compact, decoupled design. Unlike MEM, it replaces redundant multi-frame video clips with single-chunk, object-centric trajectories annotated on the current image, and uses them as evidence to update a three-level structured language memory (\textit{Action}, \textit{Subtask}, and \textit{Task}) via discrete state transitions rather than free-form summaries. Unlike specialized harness architectures, this design naturally exposes a transparent runtime interface, enabling an off-the-shelf external VLM agent to audit completion claims against before-and-after observations and rectify execution failures at test time without retraining the policy.







\section{Method}
\label{sec:method}
To resolve the perceptual aliasing formulated in Eq.~\eqref{eq:problem_formulation}, \method\ equips a VLA with an explicit memory that summarizes the observation history, rather than conditioning the policy on the history itself. Specifically, the policy needs two kinds of information from the past. From the last action chunk, it needs to know how the scene has just changed, i.e., which object moved and to where; this information is geometric, and we provide it in the image. From the task as a whole, it needs to know what has already been accomplished; this information is semantic, and we provide it as text. Following the decoupling across timescales and modalities, this memory consists of two complementary components: \emph{i).} a short-term memory that captures recent object motion as trajectories annotated on the current image, and \emph{ii).} a long-term memory that maintains task progress as a three-level structured language memory. We instantiate \method\ with $\pi_{0.5}$~\cite{pi05}, which couples a VLM with a flow-matching action expert, and query the policy once per action chunk of $H$ timesteps. At each step, the policy takes the trajectory-annotated image and the previous memory as additional inputs, and jointly predicts the next action chunk and the updated memory, formulated as:
\begin{equation}
\bigl(\mathbf{a}_{t:t+H},\; m_t\bigr) = \pi_\theta\bigl(\ell,\; \mathbf{o}_t,\; I^{\mathrm{traj}}_t,\; m_{t-H}\bigr),
\label{eq:policy}
\end{equation}
where $\ell$ and $\mathbf{o}_t$ denote the task instruction and the current observation, $I^{\mathrm{traj}}_t$ denotes the front image annotated with the object trajectories of the last action chunk, and $m_{t-H}$ denotes the structured language memory predicted at the previous step. In this way, the structured language memory acts as a recurrent state of the policy, yet remains human-readable and open to external verification (Section~\ref{sec:audit}). Moreover, the VLM decodes $m_t$ while the action expert attends only to the inputs, so that updating the memory does not delay action generation. Consequently, an updated memory influences the actions only from the next step on, after its edit has been applied. An overview of \method\ is shown in Figure~\ref{fig:overview}.

\subsection{Object Trajectories as Short-Term Memory}
\label{sec:trails}
For the short-term memory, we track task-relevant objects online from RGB with an open-vocabulary detector and a video tracker~\cite{carion2025sam3}, and annotate their trajectories over only the last action chunk directly on the front image. Restricting the trajectories to a single chunk provides direct, unambiguous evidence of what has just changed without the visual clutter that accumulates across repetitive steps, while older history is delegated to the long-term memory. Each object is assigned a fixed color shared by its trajectory and its name in the structured language memory (e.g., ``blue bowl''), binding the visual evidence to the text.

\par
Specifically, on the first frame, the detector is prompted with the nouns of the task-relevant objects, and the tracker then follows each of them online from RGB alone. A common alternative is to annotate the trajectory of the end effector~\cite{gu2024rttrajectory}. However, such a trajectory describes what the robot did rather than what it achieved: when a grasp closes on nothing, the end effector travels to the goal exactly as in a successful attempt, whereas an object that was not picked up leaves no trajectory. Therefore, we annotate the trajectories of the objects themselves, which serve as direct evidence of task progress.

\subsection{Structured Language as Long-Term Memory}
\label{sec:log}
Grounded in the object trajectories, the policy progressively updates a three-level structured language memory $m_t$ once per action chunk, from object motions (Action) and checklist progress (Subtask) to termination status (Task).

\noindent\textbf{Action level.}
To transfer the short-term visual evidence into the long-term memory, the Action level describes the motion of each tracked object with a small vocabulary of six directions, two events (\emph{picked} and \emph{placed}), and two states (\emph{still} and \emph{occluded}). At each step, the policy appends the motion shown by the current trajectory to the description of the corresponding object, which is reset once a subtask is completed. Since a few words cannot convey the extent or shape of a motion, each description is complemented by a supervised, text-decodable motion vector $z$, trained to match the trajectory embedding $z^\star$ from a separately trained encoder while remaining decodable into the motion words $w$ of the chunk through a linear classifier $g$:
\begin{equation}
\mathcal{L}_{\mathrm{latent}} = \bigl(1 - \cos(z, z^\star)\bigr) + \mathrm{BCE}\bigl(g(z),\, w\bigr).
\label{eq:latent}
\end{equation}
Here, $z^\star$ is given by a trajectory encoder trained with three losses, i.e., a reconstruction loss on the trajectory, a consistency loss between two augmented views of the same trajectory, and a supervised contrastive loss~\cite{khosla2020supervised} that pulls together trajectories described by the same motion words, and the encoder is frozen before the policy is trained. The motion words $w$ of a chunk are represented as a multi-hot vector over the vocabulary of the Action level. The predicted vector is then fed back to the policy at the next step together with the text.

\noindent\textbf{Subtask level.}
To prevent the memory from drifting or growing verbose over extended horizons, the Subtask level maintains task progress as a numbered checklist and updates it via discrete state transitions rather than free-form rewriting. At each step, the policy predicts one edit command, which is composed of one or more operations, i.e., \texttt{init} to list the items, \texttt{done $k$} to mark one or several items as completed (e.g., \texttt{done 1,2}), \texttt{reveal $k$=$\langle$text$\rangle$} to name an item that is unknown at the first step, or \texttt{none}; the command is then applied by a deterministic program. An edit that cannot be applied, e.g., one that marks an item as completed out of order, is discarded. Consequently, every update provides an explicit state boundary that can be verified externally.

\par
Moreover, the checklist must not reveal what the robot has not found out yet, e.g., which of several drawers a later subtask will use when this only becomes known during the episode. Its training labels therefore obey a causality rule, i.e., the label at any moment depends only on the episode up to that moment. An item is spelled out at the first step only if it is identical in every demonstration of the task instruction; otherwise, it is written as ``?'' and named by \texttt{reveal $k$} once its subtask has begun. What the robot finds out on the way, such as whether a drawer it opened was empty, is entered as an item of its own at the moment it becomes visible, so that a later subtask that depends on it can be decided from the structured language memory.

\noindent\textbf{Task level.}
In repetitive tasks, the current observation does not reveal how many repetitions have been completed. The Task level therefore converts the progress recorded in the checklist into an explicit termination signal, i.e., \texttt{Complete} or \texttt{Incomplete}, so that the policy decides when to stop without counting from the image or relying on an external success detector. The episode ends when the policy predicts \texttt{Complete}.

\par
Taking the cup counting task of Section~\ref{sec:exp-real} as an example, the checklist is initialized with eleven items, i.e., ``1 lift the far cup, 2 ?, 3 put the far cup back, 4 lift the middle cup, 5 ?, 6 put the middle cup back, 7 lift the near cup, 8 ?, 9 put the near cup back, 10 ?, 11 place the block on the plate'', where items 2, 5, 8, and 10 are not known at the first step. Once the far cup has been lifted and a block is seen under it, the policy predicts \texttt{done 1,2 reveal 2=far cup: has block}, so that the finding is recorded as an item of its own. After the three cups have been checked, item 10 is revealed as ``pick up block 2'', which is decided from items 2, 5, and 8 rather than from the current image. Figure~\ref{fig:overview} shows a simplified version of this checklist.

\subsection{Memory Auditing with an External Agent}
\label{sec:audit}
Since every update of the checklist is an explicit text edit, the structured language memory naturally exposes a transparent runtime interface for verification. We exploit this interface with a training-free auditing mechanism: whenever the policy marks as completed a subtask that involves picking, placing, or opening, an off-the-shelf VLM agent compares the observations before and after the subtask and judges whether it has been completed. The agent has no access to the policy and is not fine-tuned. It is queried with these two observations together with the text of the checklist item and returns a binary judgment. If the claim is accepted, the memory is left unchanged and the policy proceeds to the next subtask. If the claim is rejected, the mark is removed from the memory, and for a failed grasp or opening the arm is driven back along its recorded poses so that the policy retries from a state seen during training. Execution failures are thus rectified at test time without retraining the policy. Since the agent is invoked only at such edits rather than at every step, only a few queries are added to an episode.

\begin{figure}[t]
\centering
\includegraphics[width=\columnwidth]{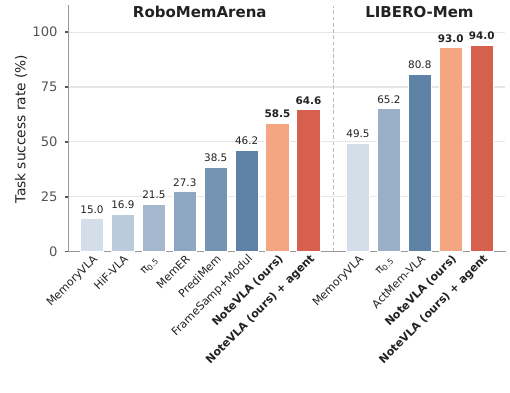}
\caption{Task success rate (\%) on \bench\ (26 tasks) and LIBERO-Mem (ten tasks), without and with the external agent. The baselines on \bench\ are the entries of its verified leaderboard.}
\label{fig:main-results}
\end{figure}

\subsection{Training}
\label{sec:model}
Given the subtask segmentation of the demonstrations, the labels of the structured language memory are generated automatically from this segmentation, the object trajectories, and the gripper commands, without any further manual annotation. For the simulation benchmarks, the segmentation combines the subtask annotations provided with the datasets with manual segmentation, whereas the real-world demonstrations are segmented manually. An object is labeled as \emph{picked} when the gripper closes on it and as \emph{placed} when the gripper opens, with a direction recorded in between whenever the end effector moves at least 1.5\,cm within half an action chunk; the remaining objects are \emph{still}, or \emph{occluded} when tracked in fewer than half of the frames. A checklist item is marked as completed at the last timestep of its subtask, and the Task level becomes \texttt{Complete} at the end of the demonstration. During training, the policy is conditioned on the labeled memory of the previous chunk, and all parameters are fine-tuned with the following objective:
\begin{equation}
\mathcal{L} = \mathcal{L}_{\mathrm{action}} + \lambda_{\mathrm{text}}\,\mathcal{L}_{\mathrm{text}} + \lambda_{\mathrm{latent}}\,\mathcal{L}_{\mathrm{latent}},
\label{eq:loss}
\end{equation}
where $\mathcal{L}_{\mathrm{action}}$ is the flow-matching loss of $\pi_{0.5}$, $\mathcal{L}_{\mathrm{text}}$ is the cross-entropy loss over the tokens of the structured language memory, and $\lambda_{\mathrm{text}} = \lambda_{\mathrm{latent}} = 0.1$. At test time, the policy is conditioned only on the structured language memory it has predicted itself. In terms of architecture, the images, the task instruction, the robot state, and the previous structured language memory are provided to the VLM as input, from which the VLM predicts the new structured language memory and the action expert predicts the action chunk, and no additional module is introduced at inference except the object tracker.

\begin{figure*}[t]
\centering
\includegraphics[width=\textwidth]{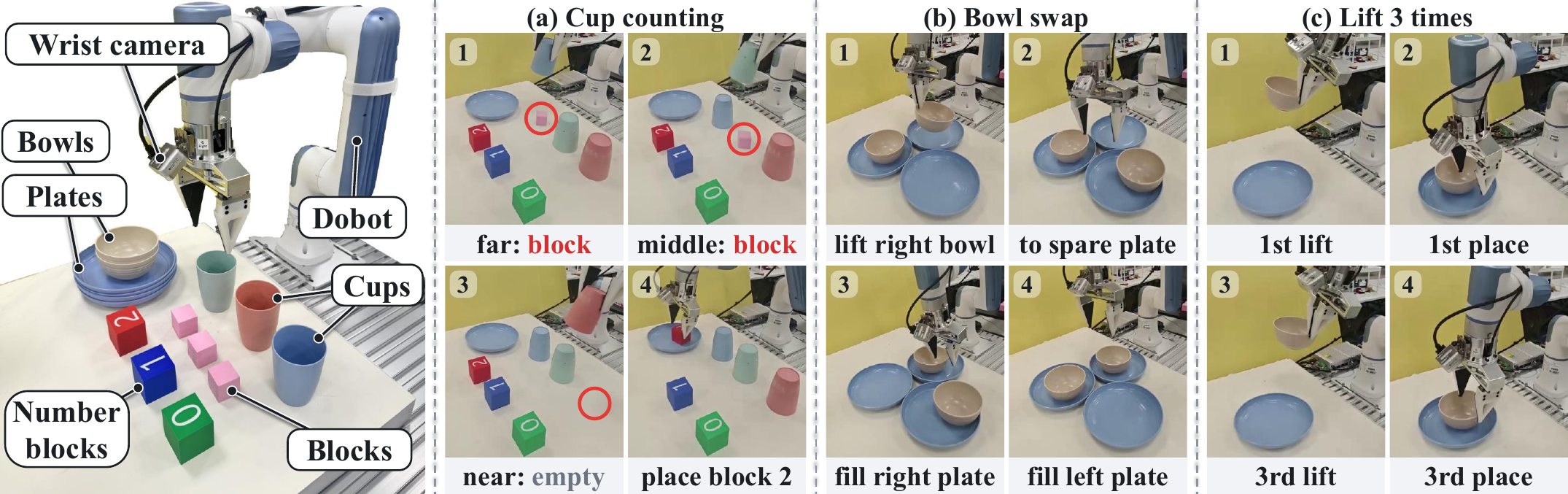}
\caption{Real-world experiments. \textit{Left:} hardware settings. \textit{Right:} key frames of each task in temporal order; a red circle marks what is found under a cup.}
\label{fig:real-setup}
\end{figure*}

\section{Experiments}
\label{sec:experiments}
Our experiments investigate three research questions:
\emph{i).}
Does \method\ enable a VLA to solve memory-dependent manipulation tasks, and how does it compare with prior memory-augmented VLAs?
\emph{ii).}
How do the short-term and long-term memories contribute to the performance of \method?
\emph{iii).} 
Can an external agent further improve \method\ without retraining the policy?

\subsection{Experimental Settings}
\label{sec:exp-setup}
We evaluate \method\ on two simulation benchmarks: \bench~\cite{robomemarena} with 26 memory-dependent manipulation tasks, and LIBERO-Mem~\cite{liberomem} with ten memory-dependent manipulation tasks (T1--T10).
\bench\ provides 100 demonstrations for each task, and its tasks fall into four categories, i.e., multi-object transferring, occlusion, counting, and sequential execution. With an average length of 1,076 steps per task, most of their subtasks cannot be decided from the current observation alone.
LIBERO-Mem focuses on object-level partial observability, where visually identical objects have to be told apart from the interaction history and repeated placements have to be counted, and provides 100 training demonstrations for each task.
For each benchmark, a single policy is fine-tuned on the full dataset with one random seed.
\method\ is built on $\pi_{0.5}$~\cite{pi05}, and all of its parameters are fine-tuned with the objective of Eq.~\eqref{eq:loss}. Both the open-vocabulary detector and the video tracker are instantiated with SAM~3~\cite{carion2025sam3}: the detector is run once on the first frame of an episode, and the tracker then follows the detected objects online on the front image.
On \bench, we run 10 trials per task and report the task success rate (TSR) and the subtask completion rate (CSR), comparing against the six entries of the verified leaderboard of the benchmark, i.e., MemoryVLA~\cite{memoryvla}, HiF-VLA~\cite{lin2026hif}, $\pi_{0.5}$~\cite{pi05}, MemER~\cite{memer}, PrediMem~\cite{robomemarena}, and FrameSamp+Modul~\cite{dai2026robomme}, with the results reported there.
TSR counts a trial as successful only when all stages of the task are completed, whereas CSR measures the fraction of stages that are completed in each trial.
On LIBERO-Mem, we run 60 trials per task (20 for each of three evaluation seeds) and report the success rate under task-specific step limits, comparing against $\pi_{0.5}$, MemoryVLA, and ActMem-VLA~\cite{zhao2026actmem}, whose results are those reported in~\cite{zhao2026actmem} under the same step limits.
Following~\cite{zhao2026actmem}, the step limit of each task is derived from the 95th percentile of the lengths of its training demonstrations and capped at 600 steps, and an episode that does not complete the task within this limit is counted as a failure, which reduces the likelihood of a policy satisfying the success condition through indiscriminate repetition of cyclic motions.
On this benchmark, the object trajectories are obtained from the segmentation of the simulator during both training and evaluation.

\noindent\textbf{Baselines.}
Among the compared methods, MemoryVLA maintains a memory bank of historical observations and retrieves task-relevant information to condition action generation, HiF-VLA encodes past dynamics as motion priors, MemER trains a high-level policy to select and track relevant keyframes, PrediMem manages a memory bank with recent and keyframe buffers through a high-level planner, and FrameSamp+Modul conditions the action expert on uniformly sampled past frames.
ActMem-VLA, which is compared on LIBERO-Mem, encodes the executed-action history with a Mamba-based memory module that conditions a lightweight PreAction Expert during early denoising, before the frozen action expert of the base VLA refines the actions.

\subsection{Simulation Results}
\label{sec:exp-main}

\noindent\textbf{\bench.}
As shown in Figure~\ref{fig:main-results}, the memory-free $\pi_{0.5}$ struggles on these tasks, highlighting the limitations of relying solely on the current observation for memory-dependent manipulation. The full results are reported in Table~\ref{tab:rma}.
In contrast, \method\ achieves an average success rate of 58.5\% across the 26 tasks, outperforming $\pi_{0.5}$ and MemoryVLA by 37.0 and 43.5 percentage points, respectively, and surpassing FrameSamp+Modul, the best entry of the verified leaderboard, by 12.3 percentage points.
Its subtask completion rate also reaches 75.8\%, compared with 63.9\% for FrameSamp+Modul, suggesting that compact structured notes preserve long-horizon progress more reliably than latent or frame-based memory.

\noindent\textbf{LIBERO-Mem.}
On LIBERO-Mem, \method\ achieves an average success rate of 93.0\% across the ten tasks, compared with 80.8\% for ActMem-VLA, 65.2\% for $\pi_{0.5}$, and 49.5\% for MemoryVLA (Figure~\ref{fig:main-results}).
It attains the highest success rate on eight of the ten tasks (T1--T8), with the largest gains over $\pi_{0.5}$ on the tasks that require tracking repetitions (T3, T4, and T6) and multi-stage object rearrangement (T7), each by more than 30 percentage points, while T9 remains the most difficult task for \method\ (80.0\%).

\noindent\textbf{External agent.}
\label{sec:exp-audit}
The external agent of Section~\ref{sec:audit} is attached to the trained policy without any retraining.
On \bench, it improves the average success rate from 58.5\% to 64.6\% and the subtask completion rate from 75.8\% to 78.9\%, reducing the trials in which the policy declares the task complete prematurely from 37 to 11 out of 260.
In terms of trials, the agent turns 16 more of the 260 trials into successes, and the share of premature completion claims among the failed trials falls from about one third to about one eighth.
On LIBERO-Mem, the agent audits the subtasks of T7--T10, whose completion is visible in the before-and-after observations, and the average success rate changes from 93.0\% to 94.0\%.
These gains validate that updating the memory via discrete state transitions exposes explicit state boundaries for reliable error auditing at test time.
We further inspect the failed trials of \method\ and find two dominant failure modes. The first is a premature completion claim, where the policy marks a subtask as completed, or declares the task \texttt{Complete}, although the subtask has not been achieved, e.g., an object is released slightly off its target, or a door is recorded as open after an unsuccessful attempt to open it. The subsequent subtasks are then executed from an incorrect memory. The second is exceeding the step limit, where the checklist is correct but the execution is too slow, e.g., the policy is still holding the object when the limit is reached. Both modes concern the execution of a subtask or the judgment of its outcome rather than forgetting what has been done, which explains why the external agent, which targets the first mode, is effective.

\begin{table}[t]
\centering
\caption{Results on \bench\ (26 tasks). Task success rate (TSR) and subtask completion rate (CSR), in \%. The results of the baselines are those of the verified leaderboard.}
\label{tab:rma}
\small
\begin{tabular}{@{}lcc@{}}
\toprule
\textbf{Method} & \textbf{TSR} & \textbf{CSR} \\
\midrule
MemoryVLA~\cite{memoryvla} & 15.0 & 35.3 \\
HiF-VLA~\cite{lin2026hif} & 16.9 & 39.8 \\
$\pi_{0.5}$~\cite{pi05} & 21.5 & 38.7 \\
MemER~\cite{memer} & 27.3 & 49.1 \\
PrediMem~\cite{robomemarena} & 38.5 & 55.2 \\
FrameSamp+Modul~\cite{dai2026robomme} & 46.2 & 63.9 \\
\midrule
\method\ (ours) & 58.5 & 75.8 \\
\method\ (ours) + agent & \textbf{64.6} & \textbf{78.9} \\
\bottomrule
\end{tabular}
\end{table}

\subsection{Ablation Studies}
\label{sec:exp-ablation}
We ablate the two memories of \method\ on LIBERO-Mem, with each variant trained on the same dataset and evaluated with the same protocol as the full model: (i) ``w/o Object Trajectories'' removes the trajectories of task-relevant objects from the current image, while the policy still predicts the structured language memory; and (ii) ``w/o Structured Language Memory'' removes the structured language memory from both the input and the prediction of the policy, while the current image remains annotated with the object trajectories.
As reported in Table~\ref{tab:ablation}, removing the object trajectories reduces the average success rate from 93.0\% to 74.0\%, whereas removing the structured language memory reduces it to 78.0\%.
The former has its largest effect on T7 and T8, which contain several identical objects (from 86.7\% to 31.7\%), while the single-object tasks T1--T6 are only mildly affected, indicating that short-window object trajectories are essential for telling apart objects that look the same.
The latter mainly degrades the tasks that require remembering which subtasks have been completed (T4, T7, T8, and T9), where the success rate drops from 86.3\% to 52.1\%, confirming that the structured language memory supplies the task progress that the current observation does not reveal.
In total, the two tasks with identical objects account for more than half of the drop caused by removing the object trajectories, while the four progress-dependent tasks account for about nine tenths of the drop caused by removing the structured language memory; the remaining six tasks change by about two percentage points on average.
The two memories are therefore complementary rather than redundant: each one mainly supports the tasks that the other cannot solve.
Attaching the external agent to the full model further raises the average success rate to 94.0\%. Since the agent audits only T7--T10 on this benchmark, this corresponds to an average gain of 2.5 percentage points on these four tasks.

\begin{table}[t]
\centering
\caption{Component ablations on LIBERO-Mem (average success rate over ten tasks, \%). Each ablation removes the indicated component from the full model.}
\label{tab:ablation}
\small
\begin{tabular}{@{}lc@{}}
\toprule
\textbf{Variants} & \textbf{Success rate (\%)} \\
\midrule
w/o Object Trajectories & 74.0 \\
w/o Structured Language Memory & 78.0 \\
\midrule
\method\ (ours) & \textbf{93.0} \\
\bottomrule
\end{tabular}
\end{table}

\subsection{Real-World Experiments}
\label{sec:exp-real}
We further evaluate \method\ on a Dobot robot arm equipped with a parallel gripper, a front camera, and a wrist camera (Figure~\ref{fig:real-setup}, left) on three memory-dependent tasks (Figure~\ref{fig:real-setup}, right): (a) \emph{Cup counting}, where the robot lifts each of three cups to check for a block under it, puts the cup back, and then places on the plate the number block whose number equals the count; (b) \emph{Bowl swap}, where the robot swaps two bowls on their plates using an empty plate; and (c) \emph{Lift 3 times}, where the robot lifts a bowl from the plate and places it back three times.
In all three tasks, the scene does not reveal what has already been done.
Specifically, cup counting requires remembering what was found under each cup after it has been put back, bowl swap requires remembering which stage of the swap has been reached, and lift 3 times requires counting repetitions that leave no trace in the scene.
For each task, we collect 50 demonstrations and fine-tune a separate policy for \method\ and for $\pi_{0.5}$, and evaluate each method with 20 trials.
The demonstrations are collected with a GELLO~\cite{wu2024gello} leader-follower teleoperation device.
As shown in Table~\ref{tab:real}, $\pi_{0.5}$ succeeds in 25\% of the trials of cup counting and in none of the trials of the other two tasks, whereas \method\ achieves 65\%, 70\%, and 90\%, respectively.

\begin{table}[t]
\centering
\caption{Real-world results. Success rate (\%) over 20 trials per task.}
\label{tab:real}
\small
\begin{tabular}{@{}lccc@{}}
\toprule
\textbf{Method} & \textbf{Cup counting} & \textbf{Bowl swap} & \textbf{Lift 3 times} \\
\midrule
$\pi_{0.5}$~\cite{pi05} & 25 & 0 & 0 \\
\method\ (ours) & \textbf{65} & \textbf{70} & \textbf{90} \\
\bottomrule
\end{tabular}
\end{table}

\section{Discussion}
\label{sec:limitations}
Although \method\ substantially improves the success rate on memory-dependent tasks, two limitations remain.
First, the labels of the structured language memory are generated from the subtask segmentation of the demonstrations. Although no manual annotation is needed once such a segmentation is available, the checklist of a new task still depends on how its demonstrations are segmented, and obtaining the segmentation automatically, e.g., with a VLM, is left for future work.
Second, the short-term memory relies on an object tracker. A tracking error, such as a trajectory that drifts onto the robot arm or an object that is lost under occlusion, is passed on to the Action level and can in turn corrupt the checklist.
In future work, we plan to evaluate \method\ on longer real-world tasks that interleave strongly memory-dependent subtasks with subtasks requiring fine manipulation, so as to examine whether the structured language memory remains reliable as the episode becomes much longer and whether taking notes affects precise control.

\section{Conclusion}
\label{sec:conclusion}
We presented \method, which gives a VLA an interpretable memory: the trajectories of task-relevant objects annotated in the current image as short-term memory, and a structured language memory that the policy updates at each step as long-term memory.
On \bench, \method\ improves the average success rate from 21.5\% to 58.5\%, and an external agent that audits the memory without retraining the policy further improves it to 64.6\%.
On LIBERO-Mem, it improves the average success rate from 65.2\% to 93.0\%, and on a physical Dobot arm it achieves 65\%--90\% on three memory-dependent tasks where the memory-free baseline achieves 0\%--25\%.
These results suggest that grounding compact, structured language notes in the recent motion of task-relevant objects is an effective and interpretable way to equip VLAs with memory.

\bibliographystyle{plainnat}
\bibliography{references}

\clearpage
\appendices

\section{Format of the Structured Language Memory}
\label{app:format}
Table~\ref{tab:app-levels} summarizes the three levels of the structured language memory described in Section~\ref{sec:log}, and Table~\ref{tab:app-edits} lists the operations of the Subtask level. The policy predicts one edit command per step, which can combine several operations.
All three levels have human-readable textual representations, with the Action level additionally augmented by a continuous, text-decodable motion vector, so the memory can be read and checked by a person or by an external agent at any step.

\begin{table}[h]
\centering
\caption{The three levels of the structured language memory.}
\label{tab:app-levels}
\small
\begin{tabular}{@{}p{0.14\columnwidth}p{0.36\columnwidth}p{0.40\columnwidth}@{}}
\toprule
\textbf{Level} & \textbf{Content} & \textbf{Update} \\
\midrule
Action & One description per tracked object (six directions, two events, two states), followed by a motion vector $z$ & Extended at each step with the motion shown by the trajectory; reset when a subtask is completed \\
\addlinespace
Subtask & A numbered checklist of subtasks & Changed by one edit command per step, which is applied by a deterministic program \\
\addlinespace
Task & \texttt{Complete} or \texttt{Incomplete} & Predicted at each step; the episode ends at \texttt{Complete} \\
\bottomrule
\end{tabular}
\end{table}

\begin{table}[h]
\centering
\caption{Operations of an edit command at the Subtask level. An edit that cannot be applied is discarded.}
\label{tab:app-edits}
\small
\begin{tabular}{@{}p{0.36\columnwidth}p{0.56\columnwidth}@{}}
\toprule
\textbf{Operation} & \textbf{Effect on the checklist} \\
\midrule
\texttt{init} & Lists the items at the first step; an item that is not known yet is written as ``?'' \\
\texttt{done $k$} & Marks item $k$ as completed; several items can be marked at once, e.g., \texttt{done 1,2} \\
\texttt{reveal $k$=$\langle$text$\rangle$} & Replaces item $k$, which was written as ``?'', by the given text once its subtask has begun \\
\texttt{none} & Leaves the checklist unchanged \\
\bottomrule
\end{tabular}
\end{table}

\noindent\textbf{Example.}
Table~\ref{tab:app-cup} shows the checklist of the cup counting task (Section~\ref{sec:exp-real}) as it is initialized at the first step, together with the edit commands that the policy predicts in one real-world episode.
What is found under each cup is recorded as an item of its own (items 2, 5, and 8), and the block to pick up (item 10) is decided from these items.
The checklist in Figure~\ref{fig:overview} is a simplified version of this one.

\begin{table}[h]
\centering
\caption{Cup counting: the checklist at the first step (top) and the edit commands predicted in one real-world episode of 33 queries (bottom).}
\label{tab:app-cup}
\small
\setlength{\tabcolsep}{3pt}
\begin{tabular}{@{}cl@{\hspace{0.8em}}cl@{}}
\toprule
\textbf{Item} & \textbf{Text} & \textbf{Item} & \textbf{Text} \\
\midrule
1 & lift the far cup & 7 & lift the near cup \\
2 & ? & 8 & ? \\
3 & put the far cup back & 9 & put the near cup back \\
4 & lift the middle cup & 10 & ? \\
5 & ? & 11 & place the block on the plate \\
6 & put the middle cup back & & \\
\bottomrule
\end{tabular}

\vspace{0.6em}
\setlength{\tabcolsep}{6pt}
\begin{tabular}{@{}cl@{}}
\toprule
\textbf{Query} & \textbf{Edit command} \\
\midrule
6 & \texttt{done 1,2 reveal 2=far cup: has block} \\
10 & \texttt{done 3} \\
15 & \texttt{done 4,5 reveal 5=middle cup: has block} \\
19 & \texttt{done 6} \\
25 & \texttt{done 7,8 reveal 8=near cup: empty} \\
27 & \texttt{done 9 reveal 10=pick up block 2} \\
31 & \texttt{done 10} \\
33 & \texttt{done 11} \\
\bottomrule
\end{tabular}
\end{table}

\section{Procedure of the External Agent}
\label{app:agent}
The external agent of Section~\ref{sec:audit} is instantiated with GPT-6.2 Sol, which is queried through its API without any fine-tuning, and proceeds as follows.
\begin{enumerate}
\item \emph{Trigger.} The agent is invoked when the policy predicts \texttt{done $k$} for a subtask that involves picking, placing, or opening. For all other edits, the memory is updated without auditing.
\item \emph{Query.} The agent receives the observation at the start of the subtask, the current observation, and the text of item $k$, and judges whether the subtask has been completed.
\item \emph{Accept.} If the claim is accepted, the memory is left unchanged and the policy proceeds to the next subtask.
\item \emph{Reject.} If the claim is rejected, the mark of item $k$ is removed from the memory. For a failed grasp or opening, the arm is additionally driven back along its recorded poses to where the attempt began, so that the policy retries from a state seen during training.
\end{enumerate}
The weights of the policy are never changed.
On LIBERO-Mem, the agent audits the subtasks of T7--T10, whose completion is visible in the before-and-after observations.

\section{Tasks and Step Limits of LIBERO-Mem}
\label{app:limits}
Table~\ref{tab:app-limits} lists the ten tasks of LIBERO-Mem~\cite{liberomem} and their step limits.
Following~\cite{zhao2026actmem}, the step limit of task $i$ is
\begin{equation}
B_i = \min\Bigl(600,\ 20\Bigl\lceil \tfrac{\mathcal{Q}_{0.95}(\mathcal{D}_i)}{20} \Bigr\rceil\Bigr),
\end{equation}
where $\mathcal{D}_i$ is the collection of the lengths of its training demonstrations and $\mathcal{Q}_{0.95}(\cdot)$ is the 95th percentile.

\begin{table}[h]
\centering
\caption{Tasks of LIBERO-Mem and their step limits (in steps).}
\label{tab:app-limits}
\small
\setlength{\tabcolsep}{3pt}
\begin{tabular}{@{}llc@{\hspace{1.0em}}llc@{}}
\toprule
\textbf{Task} & \textbf{Description} & \textbf{Limit} & \textbf{Task} & \textbf{Description} & \textbf{Limit} \\
\midrule
T1 & Bowl $\times 1$ & 180 & T6 & Bowl $\times 7$ & 600 \\
T2 & Bottle $\times 1$ & 220 & T7 & Bowl swap & 480 \\
T3 & Bowl $\times 3$ & 320 & T8 & Bowl rotation & 600 \\
T4 & Bottle $\times 3$ & 340 & T9 & Move filled basket & 360 \\
T5 & Bowl $\times 5$ & 460 & T10 & Move empty basket & 360 \\
\bottomrule
\end{tabular}
\end{table}

\end{document}